\documentclass[10pt]{article}

\usepackage[preprint]{tmlr}

\usepackage{latexsym}
\usepackage{microtype}
\usepackage{inconsolata}
\usepackage{graphicx}
\usepackage{float}
\usepackage{booktabs}
\usepackage{subcaption}
\usepackage{amsmath}
\usepackage{amssymb}
\usepackage{multirow}
\usepackage{hyperref}
\usepackage{url}

\title{Consolidating Specialized Drafters for
Multi-Domain Speculative Decoding}

\author{
    \name HamidReza Imani \email hamidreza@gwu.edu \\
    \addr Department of Electrical and Computer Engineering \\
    The George Washington University
    \AND
    \name Ali Suvizi \email ali.suvizi@gwu.edu \\
    \addr Department of Electrical and Computer Engineering \\
    The George Washington University
    \AND
    \name Rasool Sharifi \email arasool.sh2000@gmail.com \\
    \addr Molinaroli College of Engineering and Computing \\
    University of South Carolina
    \AND
    \name Tarek El-Ghazawi \email tarek@gwu.edu \\
    \addr Department of Electrical and Computer Engineering \\
    The George Washington University
}
\begin{document}

\maketitle

\begin{abstract}
In speculative decoding (SD), draft model accuracy has been a primary determinant of end-to-end autoregressive LLM generation performance. However, training a centralized, general-purpose drafter may not be feasible for inference providers due to service-level agreement constraints and data privacy concerns. Consequently, individual entities train and provide specialized drafters tailored to their respective workload domains. The coexistence of multiple specialized drafters within a shared inference environment introduces hardware efficiency challenges, as their sequential execution increases the latency of the generation pipeline. To address these challenges, we propose a framework that leverages model merging to consolidate multiple domain-specific drafters into unified proxies representing different combinations of workload domains. This framework enables inference providers to co-schedule requests from different domains within a single draft generation pass, potentially at the expense of a lower token acceptance rate. We evaluate our framework on an NVIDIA A100 GPU using the Qwen3-8B and DeepSeek-V2-Lite model families, considering workloads from five distinct domains and training five specialized EAGLE-3 drafters for each model family. Despite a mean acceptance-rate reduction of 14.1 percentage points relative to unmerged specialists across five domains and both model families, five-way DARE merging at $\gamma=3$ achieves mean generated-token throughput gains of $1.33\times$ (Qwen) and $1.24\times$ (DeepSeek) over routed drafting, and $1.14\times$ and $1.19\times$ over autoregressive generation, averaged across batch sizes 8, 16, and 32.
\end{abstract}


\section{Introduction}

Scaling LLMs into trillions of parameters has resulted in enhanced capabilities across a variety of tasks \citep{ho2020denoising, zhuang2023toolqa, brown2020language, dosovitskiy2020image}. Meanwhile, efficient deployment and sequential autoregressive generation of these models pose a challenge in real-world online settings where requests arrive in small dynamic batches and require strict latency requirements. This challenge is particularly pronounced during the decode phase, which, unlike the compute-bound prefill phase, is predominantly memory-bound at small batch sizes \citep{scalingbook}. To mitigate this bottleneck, techniques such as continuous batching \citep{yu2022orca} and speculative decoding (SD) \citep{leviathan2023fast} have been proposed to shift decoding toward the compute-bound regime.

\begin{figure}[t]
    \centering
    \includegraphics[width=\textwidth]{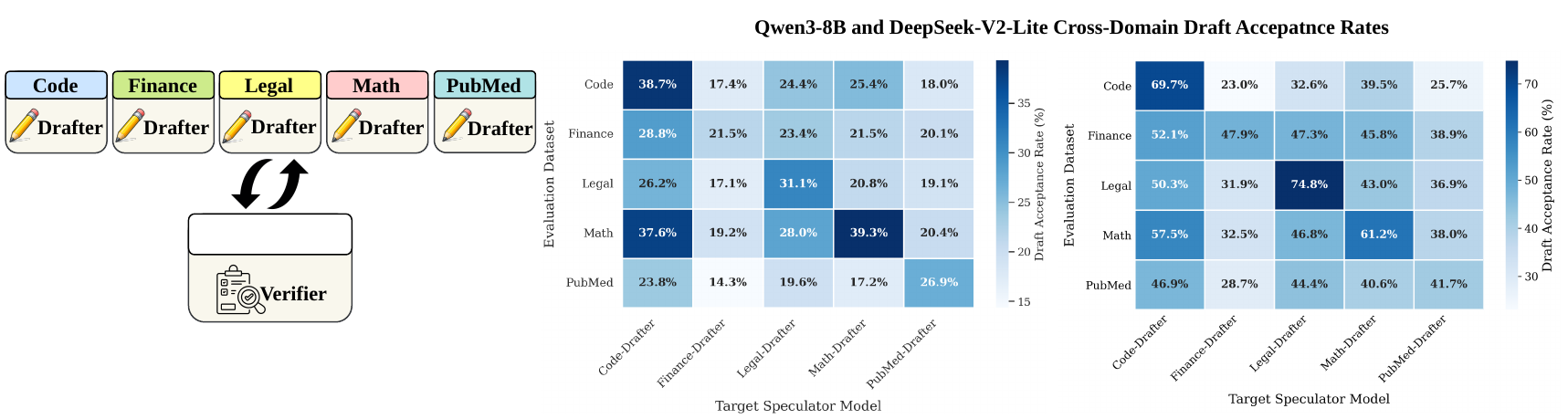}
    \caption{Challenges of multi-domain SD. (Left) Serving requests 
    from multiple domains using specialized drafters and a shared 
    verifier preserves data privacy but leads to workload fragmentation during draft generation. 
    (Middle and Right) Empirical cross-domain token acceptance rates 
    ($\alpha$) for five domain-specific drafters using Qwen3-8B and 
    DeepSeek-V2-Lite verifiers, respectively. The generally higher 
    diagonal values and lower cross-domain acceptance rates highlight 
    the benefits of domain specialization and the limitations of 
    using a single specialized drafter across heterogeneous domains. 
    See Section~\ref{sec:evaluation_methodology} and 
    Appendix~\ref{subsec:specialized_training} for details on 
    specialized drafter training.}
    \label{multidraft_SD}
\end{figure}

SD addresses this bottleneck by using a lightweight drafter to predict multiple future tokens, which are subsequently verified in parallel by the target model (verifier) in a single forward pass. By increasing the number of tokens processed per verifier forward pass, SD improves arithmetic intensity and amortizes the cost of accessing model parameters across multiple generated tokens, thereby reducing end-to-end generation latency.

The performance of SD is highly dependent on draft model accuracy, as frequent token rejection can cause the additional overhead of drafting to outweigh the benefits of speculation. While a single general-purpose drafter simplifies deployment, training such a model requires aggregating diverse datasets across entities, raising data privacy and service-level agreement (SLA) concerns. Moreover, a general-purpose drafter may not match the acceptance rates achieved by domain-specific specialists. An alternative is a decentralized approach in which entities train specialized drafters tailored to their workload characteristics and share these models rather than their raw data \citep{baseten,bentoml,kim2024unified}. The benefits of specialization are evident in our cross-domain evaluation in Figure \ref{multidraft_SD}. For example, using Qwen3-8B as the verifier, a code-specialized drafter achieves a 38.7\% acceptance rate on code tasks, whereas a PubMed-specialized drafter achieves only 18.0\% on the same workload.

However, supporting multiple specialized drafters within a shared inference environment introduces significant hardware inefficiencies. Unlike the verification phase, autoregressive draft generation typically exhibits low arithmetic intensity and is predominantly memory-bound at small batch sizes. Partitioning incoming requests across specialized drafters further reduces effective batch sizes, limiting the amortization of model weight accesses and degrading GPU utilization. Consequently, sequential execution of these drafters increases the overall drafting latency. Moreover, existing serving frameworks, such as SGLang \citep{zheng2024sglangefficientexecutionstructured} and vLLM \citep{kwon2023efficient}, are primarily designed around a single drafter configuration per serving instance, making efficient multi-drafter deployment challenging. Deploying independent instances on a shared GPU introduces resource contention, while dedicating separate GPUs to individual drafters may increase deployment costs and result in resource under-utilization. These limitations apply to most SD strategies, including standard Draft Models, Medusa \citep{cai2024medusa}, EAGLE-3 \citep{li2024eagle, li2024eagle2, li2025eagle}, and DFlash \citep{chen2026dflashblockdiffusionflash}.

To address these challenges, we propose a framework that leverages model merging to consolidate architecturally identical, domain-specific drafters into unified proxy models. Our framework allows inference providers to directly leverage users' specialized drafters without collecting their traffic for centralized training. By consolidating requests from different domains into a unified draft execution pipeline, our approach introduces a trade-off between token acceptance rate and hardware execution efficiency. We demonstrate that the hardware efficiency gains outweigh the reduction in acceptance rate, ultimately improving end-to-end inference throughput. In summary, we make the following contributions:

\begin{itemize}

    \item \textbf{Unified Draft Architecture via Model Merging:} We develop a framework consisting of a set of merged proxy drafters, each representing a different combination of workload domains. The framework dynamically selects and loads the appropriate proxy based on workload patterns, adapting the draft architecture to the characteristics of incoming requests.

    \item \textbf{High-Throughput Batched Draft Generation:} We leverage unified proxy drafters to co-schedule heterogeneous requests across multiple domains within a single draft generation pass. By replacing fragmented, sequential draft executions with a unified batch operation, our approach increases effective batch sizes, improves GPU utilization, and accelerates the speculation phase.

    \item \textbf{Empirical Evaluation:} We evaluate 2- through 5-way DARE and SLERP merges of domain-specialized EAGLE-3 drafters for Qwen3-8B and DeepSeek-
  V2-Lite on an NVIDIA A100. We compare them with routed specialist drafting and autoregressive generation across batch sizes 1--64 and lookahead lengths $
  \gamma\in\{3,5\}$. Although the $\gamma=3$ five-way DARE results show a mean token acceptance-rate reduction of 14.1 percentage points relative to
  unmerged specialists across both model families and five domains, the five-way merge improves mean end-to-end generated-token throughput over batch sizes
  8, 16, and 32 by $1.33\times$ and $1.24\times$ over routing, and by $1.14\times$ and $1.19\times$ over autoregressive generation, for Qwen and DeepSeek,
  respectively.

\end{itemize}

\section{Background}

\subsection{Speculative Decoding}
\label{sec:sd_prelim}

SD \citep{leviathan2023fast} reduces the latency of sequential auto-regressive generation by utilizing a faster, but less accurate, draft model to produce multiple candidate tokens. These tokens are then verified in parallel by the original target model. 


For a request assigned to verifier $V$, the verifier defines a target distribution $p(\cdot\mid x)$ given the current prefix $x$, while the draft defines $q(\cdot\mid x)$. Starting from $x$, the draft proposes a block of $\gamma$ tokens $\mathbf{y} = (y_1,\dots,y_\gamma)$ autoregressively from $q$. The verifier then checks these proposed tokens left-to-right.

Using Speculative Sampling presented in \citep{chen2023accelerating}, each proposed token $y_k$ is accepted via an accept-reject test with acceptance probability given by the likelihood ratio:

\begin{equation}
\Pr\left(y_k \text{ is accepted} \mid x, y_{<k}\right)
= \min\left(
1, \frac{p(y_k \mid x, y_{<k})}
        {q(y_k \mid x, y_{<k})}
\right).
\label{eq:accept_prob}
\end{equation}

The decoder commits the longest accepted prefix of $\mathbf{y}$. At the first rejection, the verifier generates a \emph{corrective} token sampled from an adjusted distribution to ensure generation quality remains consistent with the target model.

\paragraph{Defining Acceptance Rate.} In the original formulation of SD, the acceptance rate is defined as the per-token probability of acceptance for $y_k$ given a prefix. In this work, to better reflect system-level performance, we define the \emph{token acceptance rate} $\alpha$ as the expected fraction of a draft block that is accepted before the first rejection. Empirically, this is calculated as:

\begin{equation}
\alpha = \frac{\text{Total accepted draft tokens}}{\text{Total drafted tokens}} = \frac{1}{N \cdot \gamma} \sum_{i=1}^{N} L_i
\end{equation}

where $L_i$ is the number of accepted tokens in the $i$-th block (excluding the corrective token) and $\gamma$ is the block size. This aggregate metric captures the effectiveness of specialized drafters across different domains.

\section{A Framework for Unified Speculative Drafting}

\subsection{Framework Overview}
Modern LLM inference systems rely on efficient batched decoding to achieve high throughput while satisfying strict Quality of Service (QoS) requirements. Although specialized drafters can achieve higher token acceptance rates ($\alpha$) within their respective domains, their independent execution fragments the workload into smaller sub-batches, reducing arithmetic intensity and limiting GPU utilization.

\begin{figure}[t]
    \centering
    \includegraphics[width=\textwidth]{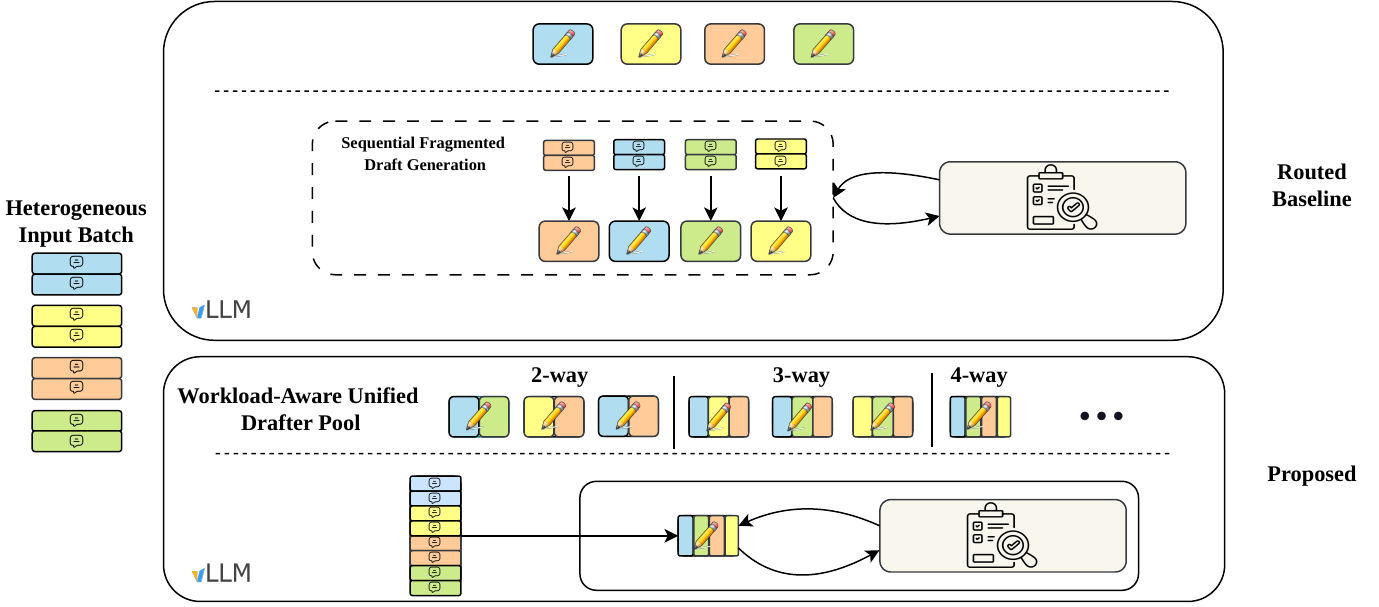}

    \caption{Comparison between the routed baseline and our proposed unified speculative decoding framework. (Top) The routed baseline hosts multiple domain-specialized drafters and a shared verifier within a single vLLM instance. Heterogeneous input batches are partitioned into domain-specific sub-batches, resulting in sequential and fragmented draft generation. (Bottom) Our proposed framework maintains a workload-aware pool of unified drafters constructed by merging different combinations of specialized drafters.}

    \label{fig:method}
\end{figure}

To address this challenge, we propose Draft Merging, a workload-aware speculative decoding framework that leverages weight-space consolidation to enable unified execution of heterogeneous requests. Rather than constructing a single general-purpose drafter, our framework maintains a collection of merged proxy drafters, each representing a different combination of workload domains. At runtime, an inference orchestrator selects and loads the appropriate proxy based on the composition of incoming requests and consolidates domain-specific sub-batches into a unified batch for draft generation. This approach enables inference providers to exploit the capabilities of specialized drafters without accessing their original training data, while trading a portion of the token acceptance rate for improved hardware execution efficiency. As illustrated in Figure \ref{fig:method}, the framework combines offline proxy construction with workload-aware runtime orchestration to improve end-to-end speculative decoding throughput.

\subsection{Offline Construction of Unified Proxy Drafters}
\label{sec:draft_merging}

In multi-domain serving environments, inference providers may need to manage a heterogeneous set of $N$ architecturally identical specialized draft models $\mathcal{D} = {D_1, D_2, \dots, D_N}$, each trained for a distinct workload domain. Since these models may be trained using private data from different entities, centralized training of a general-purpose drafter may not be feasible.

To enable unified execution without additional training, our framework leverages model merging to construct a collection of proxy drafters corresponding to different combinations of specialized models. Given a subset $\mathcal{S} \subseteq {1, 2, \dots, N}$, we construct a merged proxy $D_{\mathcal{S}}$ by consolidating the parameters of the corresponding specialized drafters. These proxies are constructed offline and made available to the inference orchestrator, allowing the system to adapt its draft configuration to changing workload patterns. We employ and extend two established techniques, DARE and SLERP, to construct these multi-domain proxy drafters.

\subsubsection{Spherical Linear Interpolation (SLERP)}

SLERP \citep{jang2024spherical} is designed to merge models by interpolating along a spherical path, preserving the geometric characteristics of high-dimensional weight vectors more effectively than simple linear averaging. For two weight tensors $W_1$ and $W_2$, the merged result is defined as:

\begin{equation}
W_{merged} = \frac{\sin((1-t)\theta)}{\sin\theta}W_1 + \frac{\sin(t\theta)}{\sin\theta}W_2
\label{eq:slerp}
\end{equation}

where $\theta = \arccos\left(\frac{W_1 \cdot W_2}{\|W_1\|\|W_2\|}\right)$ is the angle between the vectors and $t$ is the interpolation factor. To perform an \(N\)-way merge, we recursively apply SLERP, incorporating one specialized drafter at each step. At the \(k\)-th merging step, we adjust the interpolation factor to \(t=1/k\) to account for the number of previously consolidated specialists.

\subsubsection{Drop And REscale (DARE)}
DARE \citep{yu2024language} addresses parameter interference by assuming that most weight updates are redundant. To construct an $N$-way merge, we designate one specialized drafter as the reference base model $W_{base}$ and incorporate the remaining $N-1$ specialists. As DARE aggregates pruned updates through a rescaled summation of deltas, the specific order in which these specialists are introduced does not influence the final merged parameters. For each constituent model, DARE first prunes a percentage $p$ of the weight deltas relative to $W_{base}$ and then rescales the remaining deltas to maintain the total expected value of the updates:

\begin{equation}
\hat{\Delta} W_i = \text{mask} \odot (W_i - W_{base})
\end{equation}

\begin{equation}
W_{merged} = W_{base} + \frac{1}{1-p} \sum_{i=1}^{N} \hat{\Delta} W_i
\label{eq:dare}
\end{equation}

where the mask is sampled from a Bernoulli distribution with probability $1-p$.

\subsection{Workload-Aware Draft Orchestration and Cross-Domain Batching}
\label{sec:accelerated_batching}

The offline construction of merged proxy drafters enables the inference framework to adapt its draft configuration to changing workload patterns. At runtime, the inference orchestrator manages incoming requests according to their associated domains and selects the merged proxy corresponding to the current workload composition. Rather than routing domain-specific requests to isolated inference pipelines, the orchestrator loads the selected proxy and aggregates heterogeneous requests into a unified batch.

Let $\mathcal{S}$ denote the set of domains represented in the current batch and $B_i$ denote the number of requests from domain $i$. The orchestrator constructs a collective batch of size $B_{\text{total}} = \sum_{i \in \mathcal{S}} B_i$, which is processed through the corresponding merged drafter $D_{\mathcal{S}}$. The generated candidate tokens are subsequently verified by a shared target model. This unified execution strategy eliminates the need for independent draft executions across domains while preserving the underlying speculative verification mechanism.

This unified batching strategy accelerates the drafting phase by mitigating the memory bandwidth bottlenecks that typically constrain speculative generation. Because LLM decoding is primarily memory-bound, the system's performance is limited by the time required to load model parameters from VRAM to the GPU caches. In a fragmented setup, the GPU must 	independently load distinct drafter weights for every specialized drafter, incurring high memory I/O overhead for very few tokens. Conversely, our approach loads the consolidated parameters of $D_{merged}$ once per forward pass.

\subsection{End-to-End Execution Time Analysis}
\label{sec:walltime_parallel}

We evaluate the theoretical efficiency of our approach by comparing its end-to-end latency against augmented vLLM running specialized drafters sequentially. Two competing factors influence the total GPU wall-clock time: the latency reductions from consolidated batch processing and the acceptance rate ($\alpha$) regression, denoted by $\delta$. While the consolidated model predicts multiple tasks simultaneously, a lower acceptance rate necessitates more speculative iterations to generate a fixed number of tokens.

To quantify this trade-off, we define $T_d(B)$ as the latency of a single draft step for a batch size $B$ and $T_v(\gamma \cdot B)$ as the corresponding verification latency. Consider a scenario where a single GPU supports $N$ specialized drafters, each receiving $B$ requests. The baseline approach processes draft generation for each specialized drafter sequentially. Therefore, the latency for one speculative iteration with a lookahead length $\gamma$ is $L_{\text{base}} = \gamma (N \cdot T_d(B)) + T_v(N \cdot \gamma \cdot B)$. In contrast, our proposed method performs a unified batched forward pass for both drafting and verification. Thus, the proposed iteration latency becomes:

\begin{equation}
L_{\text{proposed}} = \gamma ( T_d(N \cdot B)) +  T_v(\gamma \cdot N \cdot B)
\end{equation}

Total end-to-end latency is the product of the latency per iteration and the expected number of iterations required. Because the number of iterations is inversely proportional to the average acceptance rate, we can model the total execution time for a target sequence length. Letting $\alpha$ represent the average baseline verification rate across all specialized drafters and $(\alpha - \delta)$ represent the reduced average rate for our consolidated draft model, we derive the speedup of our approach as:

\begin{equation}
\label{eq:speedup_formula}
\text{Speedup}
= \frac{E_{\text{base}}}{E_{\text{proposed}}}
\approx \left(\frac{\alpha-\delta}{\alpha}\right)
\frac{\gamma N T_d(B)+T_v(\gamma NB)}
     {\gamma T_d(NB)+T_v(\gamma NB)}.
\end{equation}

\section{Evaluation Methodology}
\label{sec:evaluation_methodology}

To evaluate the performance of our unified speculative architecture, we developed a suite of five task-specialized drafters targeting the Code, Finance, Legal, Mathematics, and PubMed domains. These models leverage the Eagle-3 \citep{li2025eagle} architecture, a autoregressive drafting mechanism that accelerates inference by predicting future hidden states through a lightweight, single-layer transformer head.

Each specialist was fine-tuned on domain-specific datasets; for instance, the Math Drafter was trained using samples from the MathInstruct \citep{yue2023mammoth} and OpenAI's GSM8K \citep{cobbe2021gsm8k} datasets. For training, we utilized the \textit{train} splits of the respective datasets, selecting a maximum of 7,000 samples per source. Reflecting the practical resource constraints typically faced by private entities during local draft training, each drafter was fine-tuned for 10,000 steps, requiring approximately 8 hours of compute time on a single NVIDIA A100 GPU for both Qwen and DeepSeek models. Further technical details regarding dataset compositions and training hyperparameters are provided in Appendix \ref{sec:appendix}.

Across all experiments, these specialized drafters are paired with Qwen3-8B and DeepSeek-V2-Lite verifiers. Our experimental evaluations are conducted on a system equipped with a single NVIDIA A100 80GB GPU, utilizing vLLM \citep{kwon2023efficient} version 0.18.0 (released April 2026) as the core serving software stack. Since our approach affects token acceptance rate and the end-to-end throughput of the system, we consider different sets of experiments for each metric.

\subsection{Token Acceptance Rate}

To evaluate how weight consolidation affects speculative performance, we measure the aggregate token acceptance rate ($\alpha$) across five targeted domains using \textit{test} or  \textit{eval} splits of the datasets mentioned in Table \ref{tab:domain_datasets}. In these experiments, verifiers are paired with unified drafters created through 2, 3, 4, and 5-way merges using DARE and SLERP merging approaches. 

Our evaluation protocol utilizes 256 prompts per domain to serve as prefixes, with a generation target of 512 tokens per prompt. We employ speculative lookahead lengths of $\gamma=3$ and $\gamma=5$ for  specialized drafters. Using vLLM's internal metrics, we calculate $\alpha$ as the ratio of total accepted tokens to total drafted tokens.

\textbf{Baseline.} We consider the independent, unmerged specialized Eagle-3 \citep{li2025eagle} drafters as our baseline for each domain, serving as the domain-specific reference for a single-domain specialist.

\subsection{End-to-End Generation Speed}

We evaluate end-to-end token generation throughput to investigate the trade-off between speculation accuracy and hardware efficiency. Our objective is to assess the performance of our unified draft architecture relative to that of the augmented vLLM baseline. We conduct experiments across batch sizes ranging from 1 to 64 to capture varying levels of request concurrency in real-world online speculative decoding serving scenarios. Aggregate throughput is calculated as the total number of generated completion tokens divided by the total end-to-end execution time.

Our proposed framework hosts a single vLLM endpoint employing the unified drafter ($D_{\mathrm{merged}}$). This configuration enables draft generation through a single forward pass per drafting step for the entire batch, regardless of the domain diversity of the individual requests.

\textbf{Routed baseline.} We evaluate domain-specific speculative decoding using an augmented vLLM server equipped with a single verifier (Qwen3-8B or DeepSeek-V2-Lite) and up to five domain-specific EAGLE drafters. Requests from heterogeneous domains are submitted concurrently, with each request tagged with its corresponding drafter head ID. Our vLLM extension loads all drafter heads and routes each request to its designated head for draft generation, while all proposed tokens are verified by the shared verifier. This baseline represents a domain-aware multi-drafter serving architecture inspired by MetaSD \citep{kim2024unified}, where drafter selection is performed using known request-domain assignments.

\subsection{Accelerated Draft Generation}

We compare the execution latency of our proposed approach with that of the augmented vLLM baseline at a batch size of 16. Since the primary source of latency reduction is consolidated draft generation, we evaluate both approaches for each model family with $\gamma = 3$. To obtain these measurements, we perform inference on the previously described system and collect execution traces using NVIDIA Nsight. We report draft generation and verification latencies separately to isolate the performance gains achieved through consolidated drafting and assess their impact on the overall speculative decoding latency.

\section{Results}

\subsection{Token Acceptance Rate}

\begin{table}[h]
\centering
\caption{Draft-token acceptance rate ($\alpha$) at $\gamma=3$ for equal-weight merged drafters. Baselines are unmerged domain specialists.}
\label{tab:equal_weight_merges_by_domain}
\resizebox{\textwidth}{!}{%
\begin{tabular}{llrrrr}
\toprule
\multirow{2}{*}{\textbf{Eval Domain}} &
\multirow{2}{*}{\textbf{Drafter / Merged Domains}} &
\multicolumn{2}{c}{\textbf{Qwen3-8B}} &
\multicolumn{2}{c}{\textbf{DeepSeek-V2-Lite}} \\
\cmidrule(lr){3-4} \cmidrule(lr){5-6}
& & \textbf{DARE} & \textbf{SLERP} & \textbf{DARE} & \textbf{SLERP} \\
\midrule
\multirow{5}{*}{\textbf{Code}}
& \textit{Baseline (Code drafter)} & \multicolumn{2}{c}{38.68\%} & \multicolumn{2}{c}{69.65\%} \\
\cmidrule(lr){2-6}
& 2-Way: Code + Math & 27.52\% & 25.73\% & 40.39\% & 37.61\% \\
& 3-Way: Code + Math + PubMed & 23.92\% & 20.44\% & 38.65\% & 37.80\% \\
& 4-Way: Code + Math + PubMed + Legal & 23.81\% & 20.71\% & 38.18\% & 37.07\% \\
& 5-Way: Code + Math + PubMed + Legal + Finance & 24.13\% & 20.12\% & 34.60\% & 33.65\% \\
\midrule
\multirow{5}{*}{\textbf{Finance}}
& \textit{Baseline (Finance drafter)} & \multicolumn{2}{c}{21.54\%} & \multicolumn{2}{c}{47.92\%} \\
\cmidrule(lr){2-6}
& 2-Way: Finance + Code & 21.29\% & 20.87\% & 35.24\% & 34.48\% \\
& 3-Way: Finance + Code + Math & 22.47\% & 21.17\% & 36.33\% & 35.73\% \\
& 4-Way: Finance + Code + Math + PubMed & 21.66\% & 18.91\% & 35.79\% & 34.75\% \\
& 5-Way: Finance + Code + Math + PubMed + Legal & 21.85\% & 18.77\% & 36.65\% & 35.90\% \\
\midrule
\multirow{5}{*}{\textbf{Legal}}
& \textit{Baseline (Legal drafter)} & \multicolumn{2}{c}{31.05\%} & \multicolumn{2}{c}{72.61\%} \\
\cmidrule(lr){2-6}
& 2-Way: Legal + Finance & 21.97\% & 21.39\% & 40.50\% & 40.43\% \\
& 3-Way: Legal + Finance + Code & 23.93\% & 22.35\% & 42.73\% & 41.58\% \\
& 4-Way: Legal + Finance + Code + Math & 23.77\% & 22.25\% & 42.37\% & 40.10\% \\
& 5-Way: Legal + Finance + Code + Math + PubMed & 22.56\% & 19.01\% & 41.40\% & 39.87\% \\
\midrule
\multirow{5}{*}{\textbf{Math}}
& \textit{Baseline (Math drafter)} & \multicolumn{2}{c}{39.34\%} & \multicolumn{2}{c}{61.76\%} \\
\cmidrule(lr){2-6}
& 2-Way: Math + PubMed & 26.71\% & 25.45\% & 45.64\% & 45.55\% \\
& 3-Way: Math + PubMed + Legal & 28.22\% & 23.67\% & 45.60\% & 45.57\% \\
& 4-Way: Math + PubMed + Legal + Finance & 27.40\% & 23.39\% & 43.28\% & 41.60\% \\
& 5-Way: Math + PubMed + Legal + Finance + Code & 29.00\% & 24.41\% & 45.88\% & 44.21\% \\
\midrule
\multirow{5}{*}{\textbf{PubMed}}
& \textit{Baseline (PubMed drafter)} & \multicolumn{2}{c}{26.91\%} & \multicolumn{2}{c}{41.70\%} \\
\cmidrule(lr){2-6}
& 2-Way: PubMed + Legal & 14.76\% & 15.89\% & 34.56\% & 33.70\% \\
& 3-Way: PubMed + Legal + Finance & 15.65\% & 15.66\% & 32.99\% & 32.98\% \\
& 4-Way: PubMed + Legal + Finance + Code & 18.31\% & 16.10\% & 35.92\% & 35.46\% \\
& 5-Way: PubMed + Legal + Finance + Code + Math & 19.01\% & 17.02\% & 35.43\% & 35.58\% \\
\bottomrule
\end{tabular}%
}
\end{table}

Table~\ref{tab:equal_weight_merges_by_domain} reports token acceptance rates ($\alpha$) at $\gamma=3$ for Qwen3-8B and DeepSeek-V2-Lite. Merging generally reduces acceptance relative to the unmerged domain specialist, although the change is not monotonic with merge width. For example, the 5-way DARE merge reduces Code acceptance from 38.68\% to 24.13\% for Qwen and from 69.65\% to 34.60\% for DeepSeek. Qwen Finance is an exception: its 3-way DARE merge reaches 22.47\%, above the 21.54\% specialist baseline.

DARE usually retains more accepted draft tokens than SLERP, but the advantage is not universal. For the 5-way Code merge, DARE achieves 24.13\% versus 20.12\% with SLERP on Qwen, and 34.60\% versus 33.65\% on DeepSeek. At $\gamma=5$, acceptance rates are lower for both model families; the full results appear in Appendix Table~\ref{tab:equal_weight_merges_by_domain_g5}.

\subsection{End-to-End Generation Speed}

\begin{figure}[t]
      \centering
      \includegraphics[width=\textwidth]{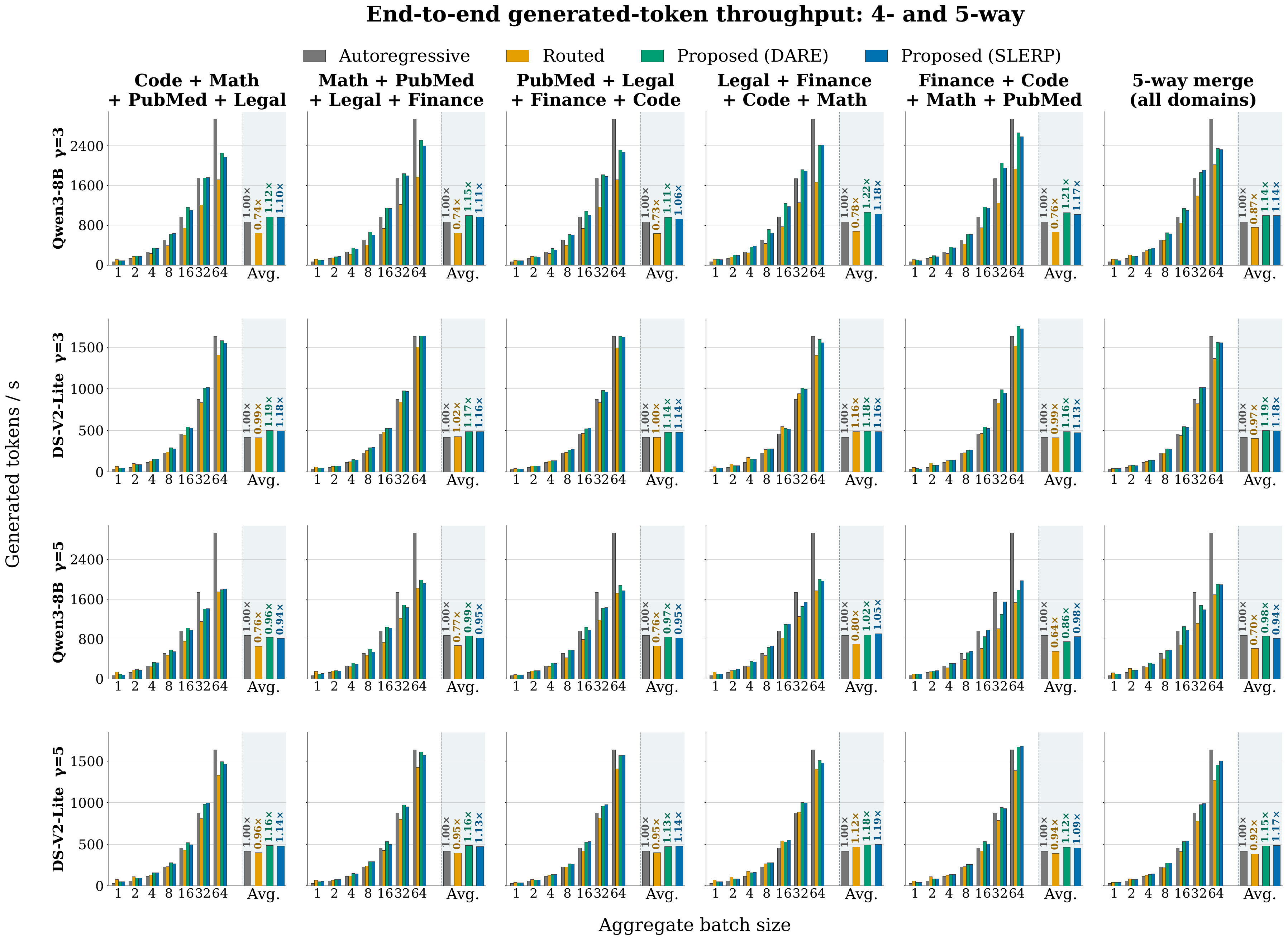}
      \caption{End-to-end generated-token throughput for Qwen3-8B and DeepSeek-V2-Lite with $\gamma\in\{3,5\}$, comparing autoregressive generation, routed
      specialist drafters, and unified drafters merged with DARE or SLERP. Columns show five 4-way merges and one 5-way merge. Each batch-size bar is the
      mean of five runs. Requests are distributed as evenly as possible across the included domains. The Avg.\ bars are arithmetic means over batch sizes 8, 16, and 32.
      Labels above them show throughput relative to the autoregressive Avg.\ bar. The autoregressive reference uses a balanced five-domain workload across
      all domains.}
      \label{fig:Nway_merges}
  \end{figure}

  Figure~\ref{fig:Nway_merges} reports end-to-end generated-token throughput for the 4- and 5-way merges. The \textit{Avg.} bars are arithmetic means over
  batch sizes $B\in\{8,16,32\}$; the numbers above them give throughput relative to the corresponding autoregressive mean. At $\gamma=3$, 4-way DARE merges
  achieve $1.09$--$1.21\times$ the autoregressive throughput with Qwen3-8B and $1.14$--$1.18\times$ with DeepSeek-V2-Lite. The single 5-way merge reaches
  $1.14\times$ and $1.19\times$, respectively. Increasing the lookahead to $\gamma=5$ has a larger cost for Qwen: its 4-way DARE results range from $0.83$
  to $0.99\times$, and its 5-way result is $0.97\times$. DeepSeek remains above autoregressive decoding at $\gamma=5$, reaching $1.11$--$1.16\times$ for 4-
  way merges and $1.15\times$ for the 5-way merge. This difference is consistent with Qwen's lower draft-token acceptance at the longer lookahead: for
  example, the Code-domain 5-way DARE acceptance rate falls from $24.13\%$ at $\gamma=3$ to $15.15\%$ at $\gamma=5$. For Qwen, the additional draft-
  generation work at $\gamma=5$ does not offset this acceptance loss.

  Adding specialists to a merge does not produce a monotonic throughput gain. The 5-way result generally falls within the range of the five 4-way
  configurations, rather than consistently exceeding them. Consolidation gives the unified drafter a larger mixed-domain batch, but reduced acceptance can offset
  that benefit. DARE usually matches or slightly exceeds SLERP in throughput, although the ranking is not uniform across configurations. The comparison
  also depends on the domains in each workload, so merge count alone does not explain the differences.

  Batch size changes which approach is preferable. At $B=1$, routed drafting is fastest in nearly all 4- and 5-way configurations. The request uses only
  one specialist head, so merging provides no cross-domain batching benefit, while the specialist can retain higher acceptance. At $B=8$, both merged
  methods outperform routing in every configuration shown in the main figure. Routing divides a mixed workload into domain-specific sub-batches, whereas
  the merged drafter processes it as one batch. At larger $B$, aggregate throughput continues to rise, but the gain over autoregressive decoding narrows
  even when merging remains faster than routing. These large batches increasingly represent offline batched workloads rather than latency-sensitive online
  serving. The boundary arrives sooner with $\gamma=5$, especially for Qwen: all its 4- and 5-way merged configurations fall below autoregressive
  throughput by $B=32$, while at $\gamma=3$ they remain above it through $B=32$ and fall below it at $B=64$.

  The 2- and 3-way results in the appendix show the same broad batch-size pattern: routing is attractive for a single request, and merging becomes more
  useful once domains share a batch. Their gains are not systematically smaller than those of larger merges; for example, DeepSeek's $\gamma=3$ DARE
  averages are approximately $1.18\times$ autoregressive throughput for both 2- and 3-way merges. This further shows that throughput depends on acceptance
  and workload composition as well as the number of merged specialists.

\subsection{Accelerated Draft Generation}
  \label{subsec:five_way_latency}

  Table~\ref{tab:five_way_latency} compares the forward-pass latency of the routed and five-way merged drafters at an aggregate batch size of $B=16$ and $
  \gamma=3$. The merged approach reduces total latency from 36.78 to 22.82\,ms for Qwen3-8B ($1.61\times$ faster) and from 69.09 to 53.78\,ms for DeepSeek-
  V2-Lite ($1.28\times$ faster). Most of the improvement comes from drafting: the routed baseline runs five domain-specific drafters sequentially, whereas
  the merged approach processes the batch with one drafter. Consequently, drafter latency falls from 16.53 to 3.09\,ms for Qwen and from 16.18 to 3.25\,ms
  for DeepSeek, while verifier latency changes comparatively little. This breakdown identifies the drafter passes as the main source of the routed
  baseline's forward-pass overhead. These latency measurements are derived from the Nsight traces shown in Appendix~\ref{app:latency_traces}, Figure~\ref{fig:latency_traces}.

  \begin{table}[h]
      \centering
      \caption{Forward-pass latency for routed and five-way merged drafting at $B=16$ and $\gamma=3$. All values are in milliseconds; $t_v$ and $t_d$
      denote verifier and drafter latency.}
      \label{tab:five_way_latency}
      \footnotesize
      \setlength{\tabcolsep}{3pt}
      \begin{tabular}{@{}llrrr@{}}
          \toprule
          \textbf{Model} & \textbf{Approach} & $\boldsymbol{t_v}$ & $\boldsymbol{t_d}$ & \textbf{Total} \\
          \midrule
          Qwen3-8B & Routed & 20.24 & 16.53 & 36.78 \\
                   & Merged & 19.72 & 3.09 & 22.82 \\
          \addlinespace
          DeepSeek-V2-Lite & Routed & 52.84 & 16.18 & 69.02 \\
                           & Merged & 50.57 & 3.25 & 53.82 \\
          \bottomrule
      \end{tabular}
  \end{table}

\section{Related Work}

\textbf{Multi-Draft and Collaborative Speculation} 
While the majority of SD research focuses on optimizing a single draft-verifier pair, a developing body of work has investigated utilizing multiple draft models to address the diversity of inference tasks. \citep{kim2024unified} proposed MetaSD, which treats draft selection as a multi-armed bandit problem to dynamically route queries to the optimal specialist. Similarly, \citep{fu2025fast} introduced Collaborative Decoding (CoS) for multi-LLM environments. Moreover, technical analyses published by inference providers in \citep{baseten, bentoml} acknowledge these benefits but highlight the orchestration overhead involved in managing these distinct pairs on shared hardware.

\textbf{Autoregressive Drafting}
To move beyond simple N-gram or small-model drafters, recent research has integrated drafting capabilities directly into the target model's feature space. Medusa \citep{cai2024medusa} utilizes multiple parallel heads to predict distinct future positions. Building on this, the Eagle family \citep{li2024eagle, li2024eagle2, li2025eagle} introduced an autoregressive drafting mechanism that utilizes a lightweight transformer head to predict future hidden states. While Eagle-1 and Eagle-2 improved latency by utilizing lookahead features, the recent EAGLE-3 \citep{li2025eagle} optimizes this for broader model families. Complementary to these, Speculative Speculative Decoding (SSD) \citep{kumar2026speculative} parallelizes the sequential speculation and verification phases by preemptively preparing candidate tokens based on predicted verification outcomes while a verification pass is still ongoing. While these strategies significantly increase the per-step acceptance rate, they remain localized to a single pipeline.

\textbf{System and Hardware Optimizations} 
Recent advancements also include addressing system-level bottlenecks through parallel execution \citep{hu2025speculative} and asynchronous architectures. PEARL \citep{liu2024parallel} and AMUSD \citep{mcdanel2024amusd} decouple the draft-verify phases, while cascade structures in CS Drafting \citep{chen2023cascade} exploit parallelism. In resource-constrained environments, Dovetail \citep{zhang2024dovetail} and SpecExec \citep{svirschevski2024specexec} leverage hybrid CPU-GPU setups while MagicDec \citep{chen2024magicdec} and BASS \citep{qian2024bass} utilize sparse KV caches for efficient processing. Moreover, in another direction, researchers have adopted parallel evaluation of multiple candidate continuations. Tree-based methods like SpecInfer \citep{miao2023specinfer} and Sequoia \citep{chen2024sequoia} utilize tree mechanisms to verify branching hypotheses in a single forward pass.

\textbf{Alternative Generation and Refinement Paradigms} Complementary efforts focus on reducing the overhead of the drafting phase itself or redefining the refinement logic. To avoid the memory cost of separate draft models, Layer Skipping techniques \cite{zhang2023draft, elhoushi2024layer} generate drafts by executing the target model with a subset of layers bypassed, trading minor accuracy drops for significant latency reductions. Other approaches eschew neural drafting entirely; Retrieval-based methods like REST \cite{he2023rest} construct drafts by matching context suffixes against a datastore of historical continuations, while N-gram strategies such as Lookahead Decoding \cite{fu2024break} utilize local sequence history to predict future tokens without additional parameters.

\section{Conclusion}

This paper presents an SD framework that addresses the hardware inefficiencies associated with serving heterogeneous requests within a shared batch using domain-specialized draft models. Unlike multi-draft routed serving, which sequentially invokes specialized drafters, our proposed approach consolidates draft generation into a single batched forward pass per drafting step. On an NVIDIA A100 GPU, the five-way DARE merge with $\gamma=3$ achieves average token generation throughput improvements of $1.33\times$ and $1.24\times$ over routed serving for Qwen3-8B and DeepSeek-V2-Lite, respectively, across batch sizes of 8, 16, and 32. Compared with autoregressive generation, the proposed approach achieves throughput improvements of $1.14\times$ and $1.19\times$, respectively. These end-to-end throughput gains are achieved despite an average token acceptance rate reduction of 14.1 percentage points relative to the unmerged specialized drafters across the five domains and both model families.

\section{Limitations}
\label{subsec:limitations_and_applicability}

The applicability of our proposed framework is contingent upon the structural homogeneity of the specialized draft models intended for consolidation. Specifically, these drafters must share an identical architecture. While our approach is compatible with diverse speculative strategies such as Eagle-1, 2, 3, or Medusa, all participants must utilize the same architectural configuration and be trained for the same verifier model. Furthermore, deploying this framework requires a collaborative serving environment where independent entities consent to the merging of their specialized weights.


\bibliographystyle{tmlr}
\bibliography{custom}

\clearpage
\appendix
\clearpage

\section{Appendix}
\label{sec:appendix}

\subsection{Training Domain-Specialized Draft Models}
\label{subsec:specialized_training}

We trained five domain-specialized EAGLE-3 drafters for each verifier family, Qwen3-8B and DeepSeek-V2-Lite, covering Code, Finance, Legal, Math, and
  PubMed. The families use the same training pipeline and optimization settings, but different draft-model configurations and separate vocabulary mappings.
  Within each family, all five specialists use the same verifier and vocabulary mapping so their weights can be merged. Table~\ref{tab:domain_datasets}
  lists the data sources, and Table~\ref{tab:shared_specialized_drafter_config} summarizes the training settings.

\begin{table}[H]
\centering
\small
\caption{Datasets used for training the domain-specialized draft models.}
\label{tab:domain_datasets}
\begin{tabular}{p{1.4cm} p{5.6cm}}
\toprule
\textbf{Domain} & \textbf{Hugging Face ID(s)} \\
\midrule
Math    & \texttt{TIGER-Lab/MathInstruct}, \newline 
          \texttt{openai/gsm8k} \\
PubMed  & \texttt{qiaojin/PubMedQA} \\
Legal   & \texttt{isaacus/legal-rag-bench} \\
Finance & \texttt{virattt/financial-qa-10k} \\
Code    & \texttt{m-a-p/CodeFeedback-} \newline 
          \texttt{Filtered-Instruction}, \newline 
          \texttt{ise-uiuc/Magicoder-} \newline 
          \texttt{Evol-Instruct-110K} \\
\bottomrule
\end{tabular}
\end{table}

For each domain, the training script first loads the target model and tokenizer, builds the corresponding domain dataset, and limits each data domain to at most \texttt{max\_samples\_per\_domain = 7000}. This cap ensures that all specialized drafters are trained under a balanced data budget and prevents domains with larger datasets from receiving a disproportionate amount of training data. During training, the verifier supplies hidden states and logits for a seven-step multi-token training objective. Each drafter initializes its embedding layer from its verifier and freezes that layer, while its remaining parameters are optimized with AdamW, a warmup followed by cosine learning-rate decay, and gradient clipping. Training uses bfloat16 model parameters and FP32 optimizer parameters.

\begin{table}[H]
\centering
\small
\caption{Shared training configuration used across all five domain-specialized EAGLE-3 drafters for each model family. The same configuration was used for Code, Finance, Legal, Math, and PubMed.}
\label{tab:shared_specialized_drafter_config}
\begin{tabular}{@{} p{3.4cm} p{3.8cm} @{}}
\toprule
\textbf{Parameter} & \textbf{Value} \\
\midrule
Target Verifier Models & \texttt{Qwen/Qwen3-8B \newline DeepSeek-V2-Lite} \\
Draft Model Type & EAGLE-3 \\
Samples per Domain & 7000 \\
Batch Size & 1 \\
Max Sequence Length & 4096 \\
Learning Rate & $1 \times 10^{-4}$ \\
Warm-up Ratio & 0.015 \\
Max Gradient Norm & 0.5 \\
Precision & bfloat16 parameters with \newline FP32 optimizer states \\
Optimizer and Scheduler & AdamW with warmup \newline cosine decay \\
Vocabulary Alignment & Separate shared t2d/d2t \newline mapping for each verifier \newline family \\
Training Supervision & Target-model hidden \newline states and logits \\
\bottomrule
\end{tabular}
\end{table}

\clearpage
\subsection{Token Acceptance Rate at $\gamma=5$}
\label{subsec:gamma5_acceptance}

Table~\ref{tab:equal_weight_merges_by_domain_g5} reports domain-wise acceptance rates for Qwen3-8B and DeepSeek-V2-Lite at $\gamma=5$. It uses the same specialist baselines and equal-weight DARE and SLERP merge configurations as the $\gamma=3$ evaluation.

\begin{table}[H]
\centering
\caption{Draft-token acceptance rate ($\alpha$) at $\gamma=5$ for equal-weight merged drafters. Baselines are unmerged domain specialists.}
\label{tab:equal_weight_merges_by_domain_g5}
\resizebox{\textwidth}{!}{%
\begin{tabular}{llrrrr}
\toprule
\multirow{2}{*}{\textbf{Eval Domain}} &
\multirow{2}{*}{\textbf{Drafter / Merged Domains}} &
\multicolumn{2}{c}{\textbf{Qwen3-8B}} &
\multicolumn{2}{c}{\textbf{DeepSeek-V2-Lite}} \\
\cmidrule(lr){3-4} \cmidrule(lr){5-6}
& & \textbf{DARE} & \textbf{SLERP} & \textbf{DARE} & \textbf{SLERP} \\
\midrule
\multirow{5}{*}{\textbf{Code}}
& \textit{Baseline (Code drafter)} & \multicolumn{2}{c}{26.22\%} & \multicolumn{2}{c}{56.22\%} \\
\cmidrule(lr){2-6}
& 2-Way: Code + Math & 17.46\% & 16.36\% & 26.93\% & 26.17\% \\
& 3-Way: Code + Math + PubMed & 14.83\% & 12.34\% & 25.87\% & 24.79\% \\
& 4-Way: Code + Math + PubMed + Legal & 15.06\% & 12.58\% & 25.22\% & 24.35\% \\
& 5-Way: Code + Math + PubMed + Legal + Finance & 15.15\% & 12.13\% & 21.99\% & 22.61\% \\
\midrule
\multirow{5}{*}{\textbf{Finance}}
& \textit{Baseline (Finance drafter)} & \multicolumn{2}{c}{13.75\%} & \multicolumn{2}{c}{35.56\%} \\
\cmidrule(lr){2-6}
& 2-Way: Finance + Code & 13.40\% & 13.09\% & 24.59\% & 23.67\% \\
& 3-Way: Finance + Code + Math & 14.07\% & 13.12\% & 25.03\% & 24.22\% \\
& 4-Way: Finance + Code + Math + PubMed & 13.42\% & 11.64\% & 24.60\% & 23.64\% \\
& 5-Way: Finance + Code + Math + PubMed + Legal & 13.69\% & 11.62\% & 25.19\% & 24.47\% \\
\midrule
\multirow{5}{*}{\textbf{Legal}}
& \textit{Baseline (Legal drafter)} & \multicolumn{2}{c}{19.97\%} & \multicolumn{2}{c}{66.11\%} \\
\cmidrule(lr){2-6}
& 2-Way: Legal + Finance & 13.88\% & 13.51\% & 28.55\% & 27.03\% \\
& 3-Way: Legal + Finance + Code & 14.79\% & 13.95\% & 30.55\% & 28.53\% \\
& 4-Way: Legal + Finance + Code + Math & 14.89\% & 13.63\% & 30.33\% & 28.81\% \\
& 5-Way: Legal + Finance + Code + Math + PubMed & 14.07\% & 11.59\% & 29.27\% & 28.83\% \\
\midrule
\multirow{5}{*}{\textbf{Math}}
& \textit{Baseline (Math drafter)} & \multicolumn{2}{c}{26.74\%} & \multicolumn{2}{c}{48.63\%} \\
\cmidrule(lr){2-6}
& 2-Way: Math + PubMed & 17.26\% & 16.10\% & 32.08\% & 31.00\% \\
& 3-Way: Math + PubMed + Legal & 18.05\% & 15.16\% & 33.39\% & 32.71\% \\
& 4-Way: Math + PubMed + Legal + Finance & 17.50\% & 14.77\% & 29.73\% & 29.65\% \\
& 5-Way: Math + PubMed + Legal + Finance + Code & 18.88\% & 15.40\% & 33.27\% & 32.41\% \\
\midrule
\multirow{5}{*}{\textbf{PubMed}}
& \textit{Baseline (PubMed drafter)} & \multicolumn{2}{c}{16.89\%} & \multicolumn{2}{c}{29.59\%} \\
\cmidrule(lr){2-6}
& 2-Way: PubMed + Legal & 9.00\% & 9.77\% & 21.79\% & 21.88\% \\
& 3-Way: PubMed + Legal + Finance & 9.63\% & 9.53\% & 20.36\% & 20.67\% \\
& 4-Way: PubMed + Legal + Finance + Code & 11.20\% & 9.87\% & 23.00\% & 22.03\% \\
& 5-Way: PubMed + Legal + Finance + Code + Math & 11.51\% & 10.36\% & 23.05\% & 22.74\% \\
\bottomrule
\end{tabular}%
}
\end{table}

\clearpage
\subsection{End-to-End Generation Speed for 2- and 3-Way Merges}
  \label{app:throughput_2_3way}

\begin{figure}[H]
      \centering
      \includegraphics[width=\textwidth]{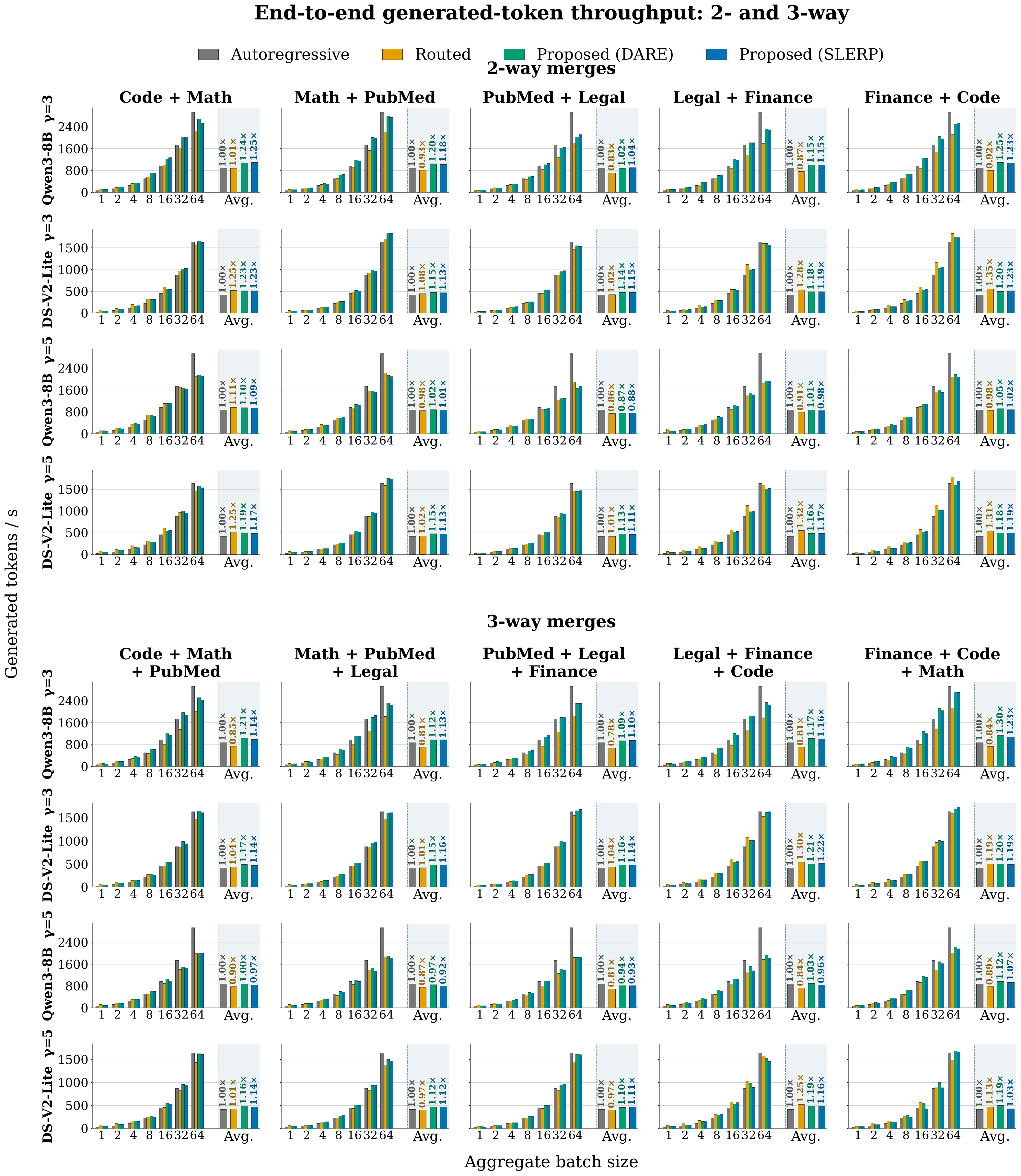}
      \caption{End-to-end generated-token throughput for 2- and 3-way merges. Each batch-size bar is the mean of five runs, with requests distributed as
      evenly as possible across the included domains. The Avg.\ bars average batch sizes 8, 16, and 32; labels above them show throughput relative to the
      autoregressive Avg.\ bar.}
      \label{fig:throughput_2_3way}
  \end{figure}

  Figure~\ref{fig:throughput_2_3way} extends the throughput comparison to 2- and 3-way merges for both model families and $\gamma\in\{3,5\}$.

\clearpage
\subsection{Forward-Pass Latency Traces}
  \label{app:latency_traces}

\begin{figure}[H]
      \centering
      \includegraphics[width=\textwidth]{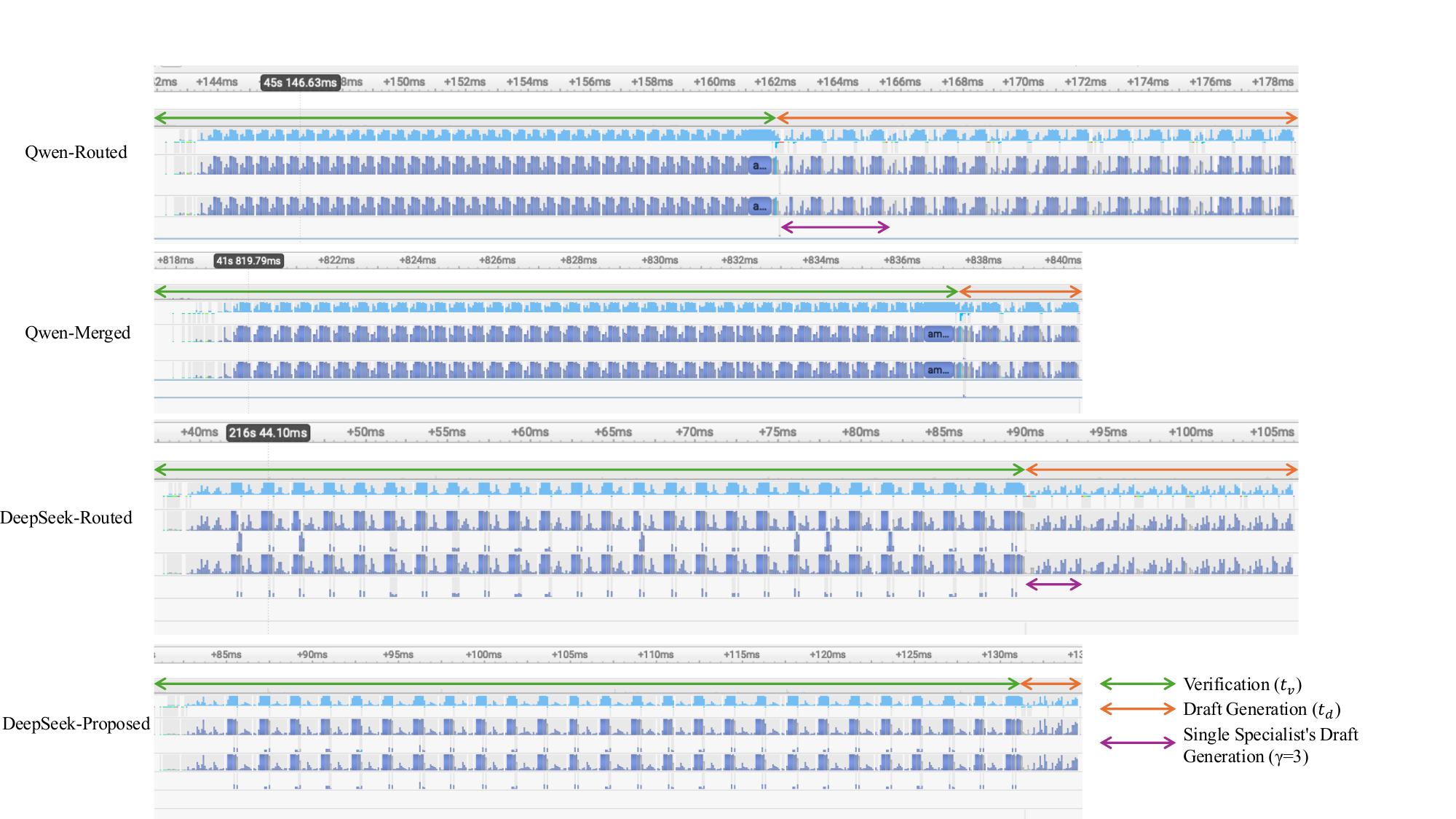}
      \caption{Forward-pass traces for routed and five-way merged drafting on Qwen3-8B and DeepSeek-V2-Lite at aggregate batch size $B=16$ and $\gamma=3$.}
      \label{fig:latency_traces}
  \end{figure}

  Figure~\ref{fig:latency_traces} shows the four traces underlying the five-way latency comparison in Table~\ref{tab:five_way_latency}. The routed approach
  invokes five specialist drafters sequentially, which accounts for its higher drafter and total forward-pass latency. Purple arrows show a single drafter's forward pass and consists of three consecutive drafting steps due to $\gamma$ being equal to 3.

\end{document}